\documentclass[10pt,twocolumn,letterpaper]{article}

\usepackage[pagenumbers]{cvpr}

\usepackage{booktabs}
\usepackage{diagbox}
\usepackage{multirow}

\usepackage[percent]{overpic}

\usepackage{tikz}
\definecolor{cvprblue}{rgb}{0.21,0.49,0.74}
\usepackage[breaklinks,colorlinks,allcolors=cvprblue]{hyperref}
\title{PersistentMem: Continual 3D Memory for Long-Horizon Video World Models}
\author{
Jiaxing Yu$^{1,2*}$, Dongyang Ren$^{1*}$, Yishuo Xu$^{1*}$,
Xiaoyu Zhan$^{1,2\ddagger}$, Dongjie Fu$^2$,\\
Xiaohong Zhang$^1$, Yuanqi Li$^1$, Jie Guo$^1$,
Yanwen Guo$^{1}$\\[3pt]
\normalsize
$^1$Nanjing University \qquad
$^2$Mogo Ace.
}

\begin{document}
\twocolumn[{%
  \renewcommand\twocolumn[1][]{#1}%
  \maketitle
  \vspace{-30pt}

  \begin{center}
    \begin{overpic}[width=\textwidth]{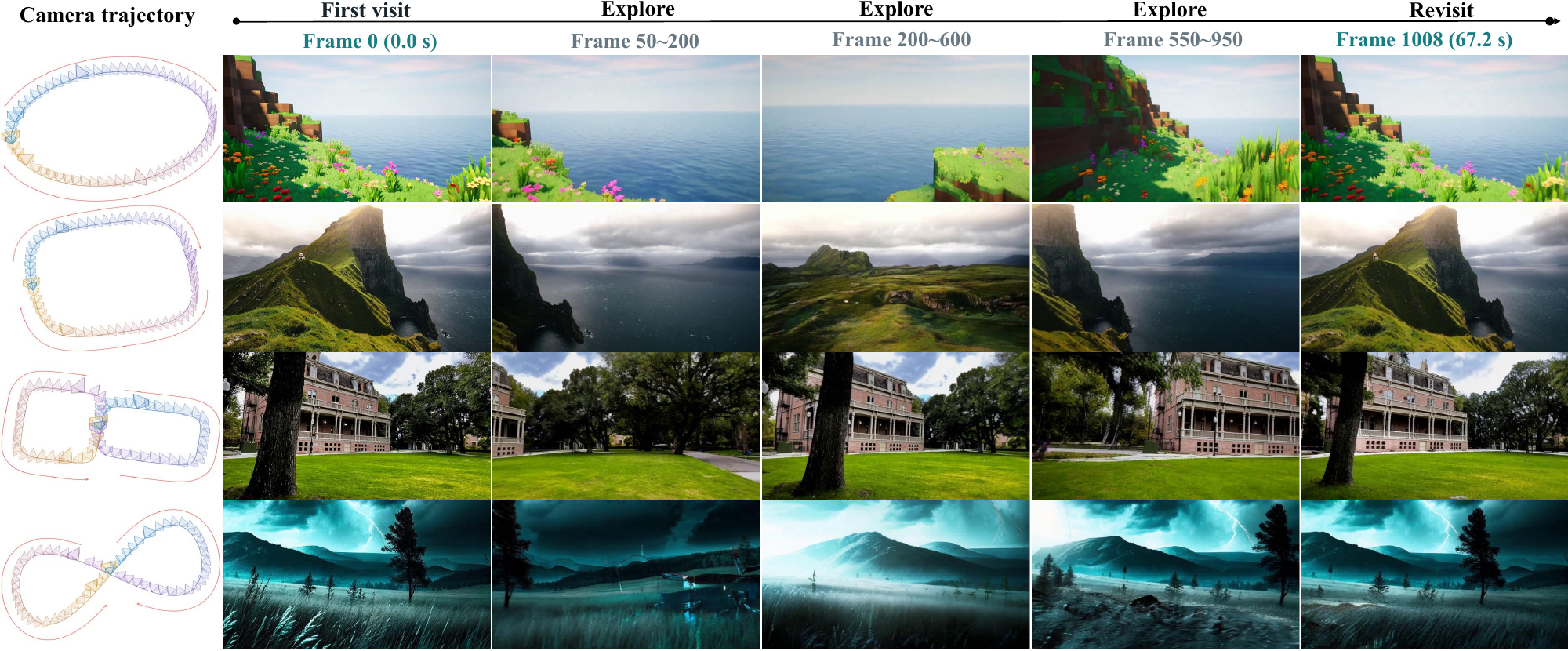}
    \end{overpic}
    \captionof{figure}{
    \textbf{PersistentMem} enables long-horizon video generation with persistent spatial consistency across diverse camera trajectories.
    It preserves scene geometry and appearance throughout extended generation.
    During exploration, previously seen structures remain consistent even after leaving the camera's field of view and being revisited.
    }
    \label{fig:teaser}
  \end{center}
}]

\begingroup
\renewcommand{\thefootnote}{}
\footnotetext{%
$^*$\,Equal contribution. \quad
$^\ddagger$\,Project leader.
}
\endgroup

\begin{abstract}
Video world models predict future states through video generation conditioned on scene history and interactive controls.
Maintaining spatial consistency remains challenging over long-horizons, particularly when revisiting previously established scenes.
Recent advances in memory mechanisms have improved generation consistency, yet their effectiveness degrades as generation extends.
We present PersistentMem, a continual 3D memory mechanism for long-horizon video world models.
Our method maintains a persistent RGB-D memory through geometric alignment and constructs 3D geometry for subsequent video generation.
We further introduce a training strategy to effectively integrate this memory into long-term video generation.
Extensive experiments demonstrate that PersistentMem maintains more stable spatial consistency than existing methods over extended rollouts.

\end{abstract}    
\section{Introduction}
Video generation has rapidly evolved into a powerful paradigm for modeling visual content. Recent foundation models~\cite{kong2024hunyuanvideo,wan2025wan,jiang2025vace} have pushed short-form video synthesis to high visual fidelity and more flexible conditional control. 
In parallel, world models seek to simulate how environments respond to actions and interactions. 
Video world models realize this capability with generative video models, continuously predicting future states as videos from scene history and interactive controls such as camera motion or user actions.

A video world model must preserve previously established scene states over extended generation. Scene structure and appearance should remain stable across time and viewpoints.
Maintaining such consistency is one of the most critical challenges for long-horizon video world models, as previously established scene states may not be faithfully preserved upon revisit.

Recent works have introduced memory mechanisms to improve consistency in video world models. Some methods retrieve relevant historical frames based on camera field of view overlap or learn compact memory representations for efficient reuse of past context~\cite{yu2025context,peng2026compression,yu2026memlearner}. 
Other methods encode multi-view history into implicit 3D memory, allowing past scene information to be queried with spatial awareness~\cite{li2026i3dm}. Explicit approaches instead register past scene information into shared 3D representations, including point clouds, latent spatial caches, and structured volumetric memories~\cite{huang2025voyager,zhao2026spatia,wang2026latentspatialmemory,lv2026octworld}.

Despite these advances, maintaining reliable spatial memory over long-horizon generation remains challenging. Directly fusing geometry reconstructed from successive chunks may introduce conflicts and accumulate errors, while frame retrieval may discard complementary local geometry contained in non-selected frames. These limitations can impair spatial coverage and the faithful recovery of previously observed scenes.

To address these challenges, we present PersistentMem, a continual 3D memory framework for long-horizon video world models. Unlike approaches that directly fuse reconstructed geometry or retrieve historical information at the frame level, PersistentMem retains selected RGB-D keyframes as independent observations and incorporates them into a shared sparse octree after geometric alignment and validation. Based on this spatial organization, we introduce a coverage-guided construction strategy that progressively selects complementary local geometry according to its additional spatial coverage for target views. We further develop a three-stage training strategy to adapt the video generator to persistent memory conditioning and mitigate error accumulation during extended generation.

Our contributions are summarized as follows:

\begin{itemize}
    \item We introduce PersistentMem, a continual 3D memory framework for long-horizon video world models, enabling persistent scene representation for consistent exploration and revisits.

    \item We develop a continual 3D memory mechanism that retains individual RGB-D keyframes, aligns them in a shared scene coordinate system, and organizes their associated geometry using a shared sparse octree. A coverage-guided construction strategy progressively selects complementary geometry according to the additional spatial coverage each candidate provides for target views.
    
    \item We propose a three-stage training strategy that progressively adapts the video generator to persistent 3D memory conditioning, with generated-history-based anti-drift training to improve consistency over extended generation horizons.
\end{itemize}

\section{Related Works}

\subsection{Video World Models}

World models learn predictive representations of environments under actions and interactions.
Recent video world models leverage generative video models as expressive environment simulators, generating future videos conditioned on camera trajectories~\cite{wang2024motionctrl,he2025cameractrl,huang2025voyager}, user actions~\cite{bruce2024genie,alonso2024diamond,valevski2025gamengen}, or other control signals.
With autoregressive and causal generation, recent approaches~\cite{yuan2026helios,alayaworld,huang2026solarwm,xu2026wonder,sun2026worldplay} have enabled longer interactive rollouts, extending video generation from short clips toward continuous environment simulation.
To further support real-time interaction, Magpie~\cite{zhan2026magpie} integrates generative video rendering with game engines.

However, long-term consistency remains a fundamental challenge for video world models. As generation proceeds, earlier frames may gradually fall outside the effective context window, leading to inconsistent reconstruction upon revisit.
Addressing this challenge requires memory mechanisms that maintain persistent scene information over extended horizons.

\subsection{Context Memory for Video World Models}

Context memory retains and reuses historical content to support long-term consistency~\cite{zhang2025framepack,wu2026worldtrace,po2025longcontext}.
A common strategy is to store historical frames and retrieve relevant ones based on the current viewpoint.
Context as Memory~\cite{yu2025context} selects historical frames according to camera field-of-view overlap.
Recent methods further improve context utilization through retrieval and compression~\cite{peng2026compression}, adaptive context selection~\cite{yu2026memlearner,cai2026moc,hu2026l2r}, and dynamic memory management~\cite{zhu2026l2m,chen2026contextforcing}.
These approaches improve access to historical information through context retrieval, compression, and memory management.
However, frame-level retrieval may favor redundant views while overlooking complementary local geometry in unselected frames.
Moreover, memories organized as frames or features do not necessarily maintain an explicit spatial representation aligned across viewpoints, limiting their ability to support consistent scene reconstruction upon revisit.

\subsection{3D Spatial Memory for Video World Models}
3D spatial memory organizes scene history into spatially aware representations, enabling consistent association across viewpoints~\cite{ren2025gen3c,zhou2025persistent3d,garcin2026persist,zhang2026worldstereo}.
Existing methods mainly adopt implicit or explicit 3D memory representations.

\noindent \textbf{Implicit 3D Memory:} 
Implicit approaches encode multi-view history into spatially aware representations without explicitly maintaining a persistent geometric scene representation.
Recent methods~\cite{hong2025relic,xu2026ucm,xiang2026viewrope} incorporate camera geometry into memory representations to improve spatial consistency across viewpoints.
I3DM~\cite{li2026i3dm} performs 3D-aware memory retrieval and alignment, while GIM-World~\cite{wei2026gimworld} encodes historical context into compact memory tokens through training with geometric supervision.
LOCI~\cite{xia2026loci} further combines recurrent memory guided by camera geometry with historical feature caching to support consistent revisits.

\noindent \textbf{Explicit 3D Memory:} 
Explicit approaches construct or maintain geometric scene representations from accumulated observations.
Several methods maintain geometric caches or scene reconstructions to provide spatial guidance for video generation across viewpoints~\cite{ren2025gen3c,wang2025evoworld,shen2026lyra2,zhang2026worldstereo,wang2026anchorweave}.
Voyager~\cite{huang2025voyager} maintains a point-based world cache for iterative exploration.
Spatia~\cite{zhao2026spatia} continuously updates a scene point cloud through visual SLAM~\cite{durrantwhyte2006slam}, supporting incremental scene mapping, while the accumulated point cloud requires continued storage and maintenance as the explored area expands.
Lyra 2.0~\cite{shen2026lyra2} maintains per-frame 3D geometry to retrieve relevant historical frames and establish correspondences with target views.
Latent Spatial Memory~\cite{wang2026latentspatialmemory} maintains a 3D latent representation of the scene, avoiding repeated conversions between RGB and latent spaces.
More recently, OctWorld~\cite{lv2026octworld} employs an adaptive sparse octree, using finer voxels for nearby regions and coarser voxels for distant regions to maintain a unified multi-resolution scene representation.

Despite their effectiveness in maintaining spatial information across viewpoints, existing 3D memory methods still face challenges in long-horizon generation. Directly integrating reconstructed geometry into a shared 3D representation may introduce conflicts due to residual depth and alignment errors, which can accumulate through successive memory updates. 
To address this issue, PersistentMem retains individual RGB-D keyframes rather than directly fusing their geometry and appearance.

\section{METHOD}

\begin{figure*}[t]
    \centering
    \includegraphics[width=\textwidth]{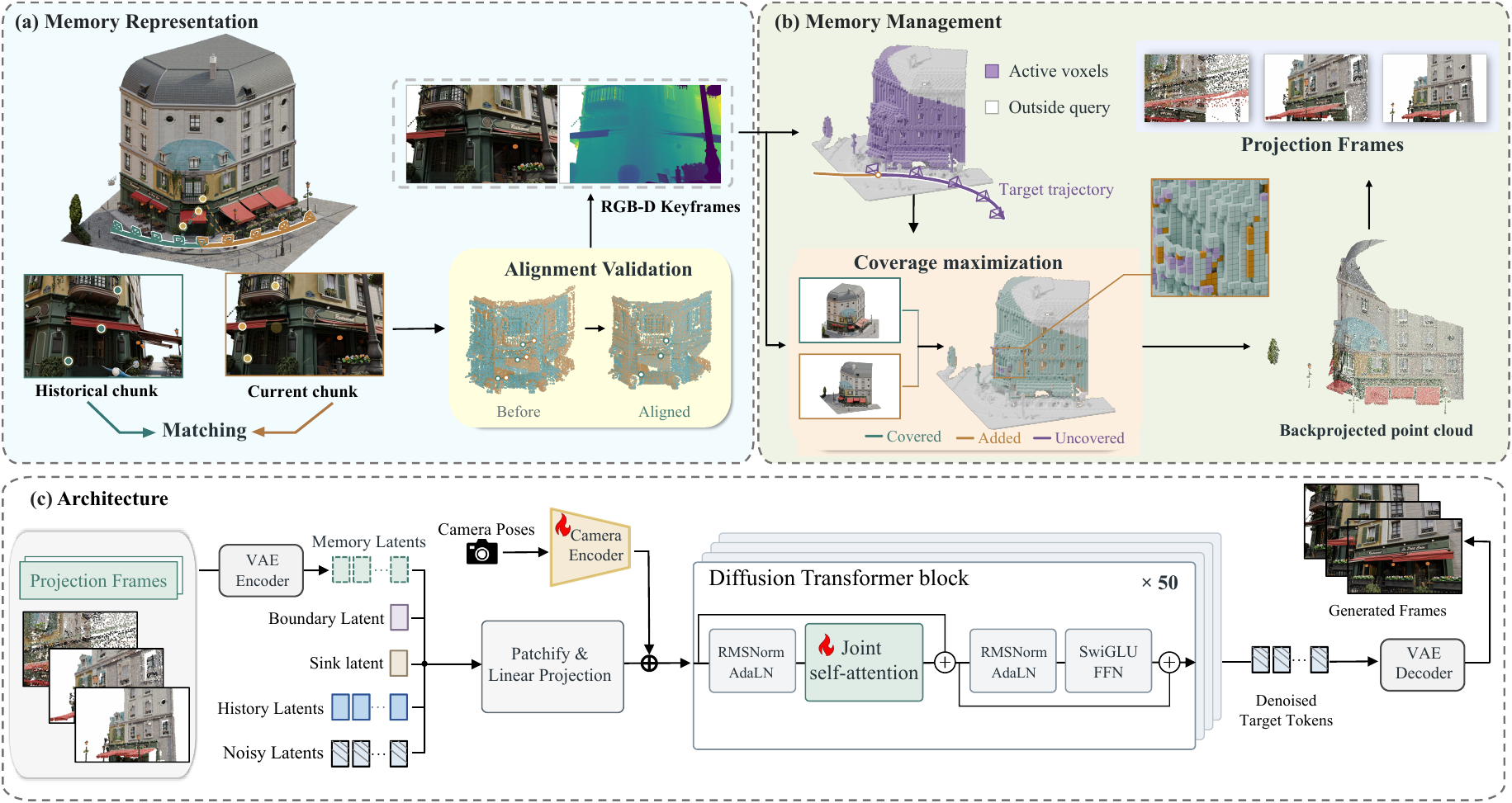}
    \caption{\textbf{Overview of the PersistentMem framework.} PersistentMem continually maintains a 3D memory through geometric alignment and incremental organization of RGB-D keyframes. The maintained memory is used to construct 3D geometry for target views, providing spatial conditioning for subsequent video generation.
}
    \label{fig:method_overview}
\end{figure*}

We present PersistentMem, a continual 3D memory framework for long-horizon video world models.
Figure~\ref{fig:method_overview} illustrates the overall framework of PersistentMem, including RGB-D keyframe reconstruction and alignment, memory organization, and memory-conditioned video generation.
PersistentMem maintains a growing set of RGB-D keyframes reconstructed from successive video chunks.
Rather than directly fusing their geometry and appearance, we retain individual keyframes as independent observations, avoiding the mixing of potentially inconsistent reconstructions while preserving their source information for subsequent geometry selection.
We align the keyframes in a shared scene coordinate system and organize their geometry in a sparse octree for incremental indexing and hierarchical querying.
Based on this organization, we then select complementary local geometry based on its additional coverage of target views to construct spatial conditions.

Overall, PersistentMem consists of the following components:

\begin{enumerate}

\item We adapt a pretrained video generation model into a camera-controlled world model and reconstruct RGB-D keyframes with MapAnything~\cite{keetha2026mapanything}. The selected keyframes are aligned with existing memory, with only geometrically validated observations retained.

\item We organize accumulated keyframes using a shared sparse octree for incremental indexing and hierarchical querying. Coverage-guided construction selects complementary local geometry according to its additional spatial coverage of target views.

\item We introduce a three-stage training strategy to adapt the video generator to persistent 3D memory, progressively incorporating historical memory and employing generated-history-based anti-drift training to mitigate error accumulation.

\end{enumerate}

\subsection{Preliminary}

\noindent\textbf{Video World Model.}
We consider a pretrained video generation model that synthesizes a video sequence conditioned on an initial image and a text prompt. 
The DiT employs bidirectional self-attention within a fixed-length video clip, allowing video latent tokens to attend to one another across all temporal positions within the clip.
The model is trained using flow matching in the latent space. Given a clean video latent $\mathbf{z}_0$ and Gaussian noise $\boldsymbol{\epsilon}\sim\mathcal{N}(\mathbf{0},\mathbf{I})$, the interpolated latent at timestep $t\in[0,1]$ is defined as
\begin{equation}
    \mathbf{z}_t
    =
    (1-t)\boldsymbol{\epsilon}
    +
    t\mathbf{z}_0.
\end{equation}
The model $f_{\theta}$ predicts the velocity field and is optimized with the flow-matching objective
\begin{equation}
    \mathcal{L}_{\mathrm{FM}}
    =
    \mathbb{E}
    \left[
        \left\|
        f_{\theta}(\mathbf{z}_t,t,\mathbf{c})
        -
        (\mathbf{z}_0-\boldsymbol{\epsilon})
        \right\|_2^2
    \right],
\end{equation}
where $\mathbf{c}$ denotes the conditioning signals and $\mathbf{z}_0-\boldsymbol{\epsilon}$ is the target velocity field. 

To extend video generation toward video world modeling, camera trajectories can be incorporated as conditioning signals, providing the model with information about camera motion during generation.
Camera parameters are commonly encoded into embeddings and injected into the video backbone to condition its spatiotemporal features:
\begin{equation}
    \mathbf{h}_k
    =
    \mathbf{v}_k
    +
    E_{\mathrm{cam}}(\mathbf{a}_k),
\end{equation}
where $\mathbf{v}_k$ and $\mathbf{h}_k$ denote the video features before and after camera conditioning at temporal position $k$, respectively. $\mathbf{a}_k$ represents the corresponding relative camera action, and $E_{\mathrm{cam}}$ denotes a learnable camera encoder.
In this work, we build upon MiniMax-H3~\cite{minimax2026h3} and introduce a learnable camera adapter that encodes relative camera actions into embeddings, which are added to the corresponding video features after the input projection.

\noindent\textbf{Autoregressive World Modeling.}
Conventional video generation models typically generate a single video segment of limited duration.
Autoregressive video world models extend this capability by sequentially generating video chunks conditioned on historical context and control signals.
Specifically, a video sequence is represented as
\begin{equation}
    \mathcal{V}
    =
    \{\mathbf{V}^{1},\mathbf{V}^{2},\ldots,\mathbf{V}^{N}\},
\end{equation}
where $\mathbf{V}^{i}$ denotes the $i$-th video chunk containing $T$ frames, and $\mathbf{C}^{i}$ denotes its corresponding camera trajectory. 
At each autoregressive step, the next video chunk is generated conditioned on the available historical context, camera actions, and text prompt:
\begin{equation}
    \mathbf{V}^{i}
    =
    \mathcal{G}_{\theta}
    \left(
        \mathbf{H}^{i},
        \mathbf{A}^{i},
        \mathbf{y}
    \right),
\end{equation}
where $\mathbf{H}^{i}$ denotes the historical visual context, $\mathbf{A}^{i}$ represents the relative camera actions derived from $\mathbf{C}^{i}$, and $\mathbf{y}$ is the text prompt. 

However, limited historical context makes long-horizon spatial consistency challenging. PersistentMem addresses this by maintaining geometrically aligned RGB-D keyframes and reusing their geometry and appearance to guide subsequent video generation.

\subsection{Memory Representation}
\label{sec:memory_construction}

We progressively construct a persistent 3D memory from successive video chunks, retaining geometrically aligned and validated RGB-D keyframes as independent observations.

\noindent\textbf{Geometry Estimation.}
Given the $i$-th video chunk $\mathbf{V}^{i}$ and its camera trajectory $\mathbf{C}^{i}$, we employ the pretrained MapAnything~\cite{keetha2026mapanything} to estimate per-pixel depth and geometric confidence for 3D reconstruction.
The resulting RGB-D observations provide candidate geometry for subsequent cross-chunk alignment and validation.

\noindent\textbf{Cross-Chunk Geometric Alignment.}
Generated video chunks may exhibit inconsistencies in camera poses and estimated depth, leading to geometric misalignment across chunks.
We align newly reconstructed RGB-D observations with historical references and validate their geometric consistency before incorporating them into memory.

We initialize the camera poses of each new chunk using the aligned camera pose of the previous chunk's last frame:
\begin{equation}
    \tilde{\mathbf{C}}_{t}^{i+1}
    =
    \hat{\mathbf{C}}_{\mathrm{end}}^{i}
    \Delta\mathbf{C}_{t}^{i+1},
\end{equation}
where $\hat{\mathbf{C}}_{\mathrm{end}}^{i}$ denotes the aligned camera pose of the last frame in chunk $i$, and $\Delta\mathbf{C}_{t}^{i+1}=(\mathbf{C}_{0}^{i+1})^{-1}\mathbf{C}_{t}^{i+1}$ represents the relative camera transformation derived from the input trajectory.
Here, $\tilde{\mathbf{C}}_{t}^{i+1}$ denotes the initialized camera pose, and all camera poses are represented as camera-to-world transformations.

Based on the initialized poses, we establish multi-view feature correspondences between candidate frames in the new chunk and historical references to estimate their geometric alignment.
We reserve held-out correspondences for independent validation and evaluate the alignment using reprojection errors, spatial coverage, and depth consistency.
Depth alignment is performed separately from camera pose estimation.
Only observations satisfying the geometric validation criteria are retained as RGB-D keyframes and incorporated into memory.
Newly validated keyframes can subsequently serve as references for aligning additional frames.

\noindent\textbf{Memory Representation and Integration.}
Rather than fusing reconstructed geometry into a single point cloud, we retain individual RGB-D keyframes as independent observations, preserving their geometry, appearance, and source information.
Each keyframe contains an RGB image, estimated depth, geometric confidence, and aligned camera parameters.
Specifically, the $j$-th keyframe is represented as
\begin{equation}
    \mathcal{S}_{j}
    =
    \left(
        \mathbf{I}_{j},
        \mathbf{D}_{j},
        \mathbf{Q}_{j},
        \hat{\mathbf{C}}_{j},
        \gamma_j,
        k_j,
        f_j
    \right),
\end{equation}
where $\mathbf{I}_{j}$, $\mathbf{D}_{j}$, and $\mathbf{Q}_{j}$ denote the RGB image, depth map, and confidence map, respectively.
$\hat{\mathbf{C}}_{j}$ and $\gamma_j$ represent the aligned camera pose and depth-scale factor, while $(k_j,f_j)$ records the source chunk and frame index.
Together, the depth map, camera pose, and scale factor allow each keyframe's geometry to be reconstructed in the shared scene coordinate system.
The reconstructed geometry is organized in a shared sparse octree while preserving the original RGB-D observations.
After each generated chunk, only newly validated keyframes are incrementally added to the memory for subsequent spatial querying and video generation.

\subsection{Memory Management}
\label{sec:memory_maintenance}

As video generation extends over long horizons, the growing collection of RGB-D keyframes requires efficient spatial organization and querying.
We employ a shared sparse octree to support incremental spatial indexing, hierarchical querying, and coverage-guided 3D construction.

\noindent\textbf{Incremental Spatial Indexing.}
We organize the geometry associated with historical RGB-D keyframes using a shared sparse octree $\mathcal{H}$ in the scene coordinate system.
Each leaf node maintains references to RGB-D samples within its spatial region, while preserving their associations with individual keyframes.
After each generated chunk, we incrementally update the octree with newly validated RGB-D keyframes:
\begin{equation}
    \mathcal{H}^{i}
    =
    \operatorname{Update}
    \left(
        \mathcal{H}^{i-1},
        \mathcal{S}_{\mathrm{new}}^{i}
    \right),
\end{equation}
where $\mathcal{S}_{\mathrm{new}}^{i}$ denotes the set of newly validated RGB-D keyframes from chunk $i$.
This incremental update avoids rebuilding the entire spatial index as new observations are incorporated.
\noindent\textbf{Hierarchical Spatial Querying.}
Given the target camera trajectory $\mathcal{C}^{i+1}$, we query the shared octree to identify spatial regions within the target viewing frustums.
For each node $v$ with bounding box $B_v$, its spatial relation to the viewing frustum $F_t$ of target camera $C_t$ is defined as
\begin{equation}
    \rho_t(v)=
    \begin{cases}
        0, & B_v \cap F_t = \varnothing,\\
        1, & B_v \subseteq F_t,\\
        2, & \text{otherwise}.
    \end{cases}
\end{equation}
Nodes outside the frustum are excluded, while fully contained nodes and their descendants are marked as active without further traversal.
Partially intersecting nodes are recursively examined at finer levels.
Applying this procedure across the target trajectory identifies active spatial regions at different octree levels.
Their associated RGB-D samples form the candidate geometry for subsequent coverage-guided construction, without requiring the selection of entire historical keyframes.

\noindent\textbf{Coverage-Guided 3D Construction.}
Given the active spatial regions, we progressively construct 3D geometry for the target chunk by selecting complementary local geometry from historical RGB-D keyframes.
Each active octree node $v$ defines a candidate subset $\mathcal{P}_v$ consisting of the RGB-D samples associated with its spatial region.
Let $\mathcal{G}$ denote the constructed geometry, initially empty, and $\mathcal{P}_{\mathrm{active}}$ denote the collection of candidate subsets.

To compare candidates across different octree levels, we map their geometry to a common voxel resolution.
The incremental coverage of each candidate is defined as
\begin{equation}
    \Delta_v(\mathcal{G}) =
    \left|
    \mathcal{V}(\mathcal{P}_v)
    \cap
    \left(
    \mathcal{V}_{\mathrm{active}}
    \setminus
    \mathcal{V}(\mathcal{G})
    \right)
    \right|,
\end{equation}
where $\mathcal{V}(\cdot)$ denotes the occupied voxels at the common spatial resolution, and $\mathcal{V}_{\mathrm{active}}$ denotes the active voxels identified through hierarchical spatial querying.
This measure counts only previously uncovered active voxels, preventing overlapping candidates from contributing redundant coverage.

We iteratively select the candidate providing the largest additional coverage:
\begin{equation}
    \mathcal{P}^{*}
    =
    \arg\max_{\mathcal{P}_v \in \mathcal{P}_{\mathrm{active}}}
    \Delta_v(\mathcal{G}),
    \qquad
    \mathcal{G}
    \leftarrow
    \mathcal{G}\cup\mathcal{P}^{*}.
\end{equation}
After each selection, the covered voxel set is updated and the selected candidate is removed from the candidate pool.
The process terminates when no remaining candidate provides additional active coverage.
This greedy strategy prioritizes complementary local geometry rather than entire historical keyframes, providing spatial conditions with broader coverage for subsequent video generation.

\noindent\textbf{Memory Injection.}
Given the constructed 3D geometry, we render reference frames along the target camera trajectory and encode them into video latents using the frozen VAE.
The resulting memory latents are incorporated into the video generator as spatial conditioning to guide subsequent video generation.

\section{EXPERIMENTS}

\begin{table*}[t]
    \centering
    \caption{Quantitative comparison of world generation quality on WorldScore.
    Results are averaged across all evaluation samples. Higher values indicate better performance for all metrics.
    The highest values are highlighted in bold, while the next highest values are underlined.
}
    \label{tab:worldscore_comparison}
    \begingroup
    \small
    \setlength{\tabcolsep}{3.5pt}
    \renewcommand{\arraystretch}{1.15}
    \resizebox{0.7\textwidth}{!}{%
    \begin{tabular}{@{}l|c|ccccccc@{}}
    \noalign{\hrule height 0.8pt}
    Method &
    \begin{tabular}[c]{@{}c@{}}
        \textbf{Average}\\\textbf{Score} $\uparrow$
    \end{tabular} &
    \begin{tabular}[c]{@{}c@{}}Camera\\Ctrl\end{tabular} &
    \begin{tabular}[c]{@{}c@{}}Object\\Ctrl\end{tabular} &
    \begin{tabular}[c]{@{}c@{}}Content\\Align\end{tabular} &
    \begin{tabular}[c]{@{}c@{}}3D\\Const\end{tabular} &
    \begin{tabular}[c]{@{}c@{}}Photo\\Const\end{tabular} &
    \begin{tabular}[c]{@{}c@{}}Style\\Const\end{tabular} &
    \begin{tabular}[c]{@{}c@{}}Subject\\Quality\end{tabular}
    \\[2pt]
    \hline

    Lyra 2.0~\cite{shen2026lyra2}
    & 50.31
    & \textbf{58.15}
    & \underline{60.13}
    & 46.55
    & \underline{49.80}
    & 36.88
    & 75.67
    & \underline{24.96} \\

    SolarWM~\cite{huang2026solarwm}
    & 51.95
    & \underline{56.68}
    & 42.96
    & 45.80
    & 38.24
    & \underline{82.83}
    & 73.27
    & 23.90 \\

    OctWorld~\cite{lv2026octworld}
    & 44.45
    & 51.47
    & 55.59
    & 47.68
    & 32.05
    & 33.92
    & 65.89
    & 24.56 \\

    AlayaWorld~\cite{alayaworld}
    & \textbf{58.12}
    & 48.49
    & 59.09
    & \underline{51.17}
    & \textbf{50.75}
    & \textbf{84.07}
    & \textbf{80.70}
    & \textbf{32.57} \\

    \hline
    \textbf{Ours}
    & \underline{53.90}
    & 55.61
    & \textbf{63.14}
    & \textbf{58.45}
    & 38.73
    & 57.23
    & \underline{80.07}
    & 24.10 \\

    \noalign{\hrule height 0.8pt}
    \end{tabular}%
    }

    \par\vspace{3pt}
    \begin{minipage}{0.7\textwidth}
    \scriptsize
    
    \end{minipage}
    \endgroup
\end{table*}

\subsection{Implementation Details}
We build PersistentMem based on the pretrained 33B-parameter MiniMax-H3~\cite{minimax2026h3}. We fine-tune the self-attention modules in all 50 transformer blocks and train an additional camera adapter, with approximately 7.71B trainable parameters in total. The remaining backbone parameters, video VAE, text encoder, and MapAnything are frozen. 
Camera poses are encoded into Plücker ray features and projected into the backbone feature space. The camera embeddings are added to the video tokens after the input projection, before entering the transformer blocks.
For memory conditioning, the constructed 3D geometry is projected into the target views and encoded by the frozen VAE to obtain spatial memory latents.
We select 14 memory latents, one boundary latent, four history latents, and one persistent sink latent. The boundary latent is taken from the preceding chunk's final latent, while the history latents and sink latent are obtained from recent video latents and initial frame, respectively. These conditions are concatenated with the noisy target latents as input to the transformer.
We construct 10,000 pairs of short video clips from the Context-as-Memory dataset~\cite{yu2025context} for training and generate new video captions using Qwen3-VL-8B-Instruct~\cite{bai2025qwen3vl}. We additionally include 10,000 training samples from SpatialVID~\cite{wang2025spatialvid}. Each video chunk contains 73 frames at 15 fps, corresponding to approximately 4.8 seconds.
We adopt a three-stage flow-matching training strategy with the AdamW optimizer. Stage 1 supervises two consecutive video chunks, while Stage 2 incorporates two historical chunks and supervises two subsequent chunks. Both stages are trained for 5,000 steps. 
Stage 3 further introduces anti-drift training by conditioning on generated histories obtained through multiple denoising steps, while using clean future chunks as supervision. Stage 3 is trained for 2,000 steps.

\subsection{Comparisons}

\noindent \textbf{Settings.}
For evaluation, we randomly select 100 images of static scenes from the WorldScore~\cite{duan2025worldscore} benchmark, covering diverse indoor and outdoor environments, with a higher proportion of outdoor scenes, in both photorealistic and voxel-style appearances.
Beyond the predefined camera trajectories in WorldScore, we design more challenging trajectories with revisits for each scene, ranging from 10 seconds to over one minute.

We compare PersistentMem with four video world models that employ different forms of spatial or temporal memory.

World generation quality is evaluated using the static metrics of WorldScore, with an adjusted camera control metric to accommodate our more challenging trajectories. The remaining metrics are unchanged. Revisit consistency is measured using LPIPS, SSIM, and PSNR.

\begin{table}[htbp]
    \centering
    \caption{Quantitative comparison of revisit consistency on a fixed evaluation subset, with generation lengths ranging from 2 to 6 video chunks. Results are averaged across scenes.
    }
    \label{tab:revisit_short}
    \setlength{\tabcolsep}{5pt}
    \small
    \vspace{-2mm}

    \begin{tabular}{lccc}
    \toprule
    \textbf{Method} &
    \textbf{LPIPS $\downarrow$} &
    \textbf{SSIM $\uparrow$} &
    \textbf{PSNR $\uparrow$} \\
    \midrule

    Lyra 2.0~\cite{shen2026lyra2}
    & 0.5442 & 0.3626 & \underline{13.51} \\

    SolarWM~\cite{huang2026solarwm}
    & 0.6421 & 0.3084 & 11.38 \\

    OctWorld~\cite{lv2026octworld}
    & \underline{0.3876} & \underline{0.4368} & 13.32 \\

    AlayaWorld~\cite{alayaworld}
    & 0.6338 & 0.3171 & 12.51 \\

    \midrule
    \textbf{Ours}
    & \textbf{0.3519} & \textbf{0.5169} & \textbf{18.33} \\

    \bottomrule
    \end{tabular}
\end{table}

\begin{table}[htbp]
    \centering
    \caption{
    Quantitative comparison of revisit consistency for generation lengths ranging from 8 to 14 video chunks.
    }
    \label{tab:revisit_long}
    \setlength{\tabcolsep}{3pt}
    \small
    \vspace{-2mm}

    \begin{tabular}{l|cccc}
    \noalign{\hrule height 0.8pt}

    \multirow{2}{*}{
        \diagbox[
            width=2.6cm,
            height=2.5\baselineskip
        ]{
            \footnotesize\bfseries Methods
        }{
            \footnotesize\bfseries LPIPS
        }
    }
    & \multicolumn{4}{c}{\textbf{Number of Chunks}} \\
    \cline{2-5}

    & \textbf{8}
    & \textbf{10}
    & \textbf{12}
    & \textbf{14} \\
    \hline

    Lyra 2.0~\cite{shen2026lyra2}
    & 0.5760
    & 0.6390
    & \underline{0.6257}
    & \underline{0.6386} \\

    SolarWM~\cite{huang2026solarwm}
    & 0.6938
    & 0.7381
    & 0.7734
    & 0.7465 \\

    OctWorld~\cite{lv2026octworld}
    & \underline{0.5242}
    & 0.6371
    & 0.6412
    & 0.6577 \\

    AlayaWorld~\cite{alayaworld}
    & 0.6444
    & \underline{0.6320}
    & 0.7486
    & 0.6917 \\

    \hline
    \textbf{Ours}
    & \textbf{0.3374}
    & \textbf{0.4414}
    & \textbf{0.3778}
    & \textbf{0.3853} \\

    \noalign{\hrule height 0.8pt}
    \end{tabular}
\end{table}

\begin{figure*}[htbp]
    \centering
    \setlength{\abovecaptionskip}{3pt}
    % \vspace{-3mm}
    \includegraphics[width=\textwidth]{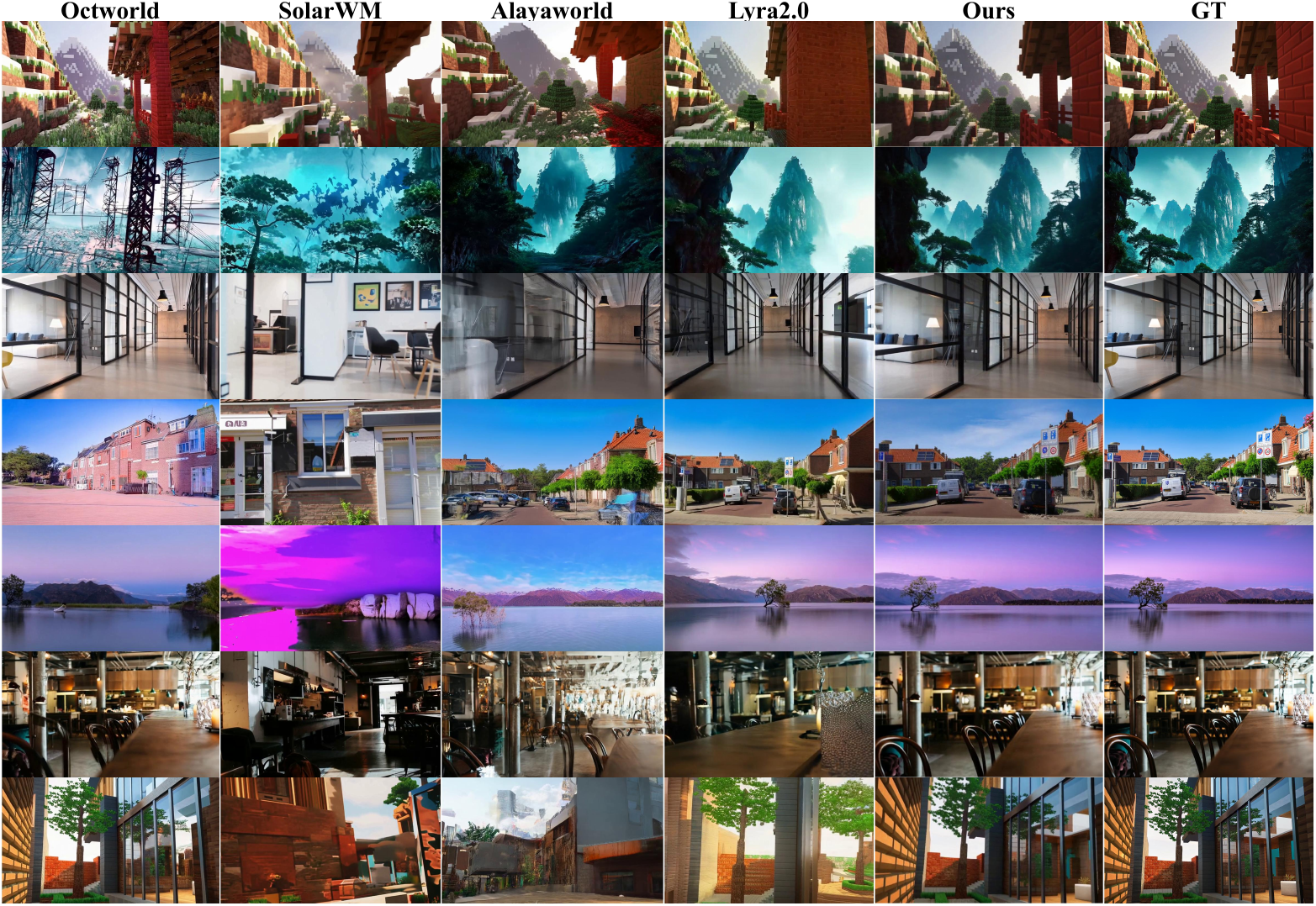}
    \caption{Qualitative comparison of revisit consistency over 2 to 6 video chunks. Each row shows the revisit results of different methods for the same scene and camera trajectory, with the ground truth (GT) shown in the last column.
}
    \label{fig:short_revisit}
\end{figure*}

\begin{figure*}[htbp]
    \centering
    \setlength{\abovecaptionskip}{3pt}
    \includegraphics[width=\textwidth]{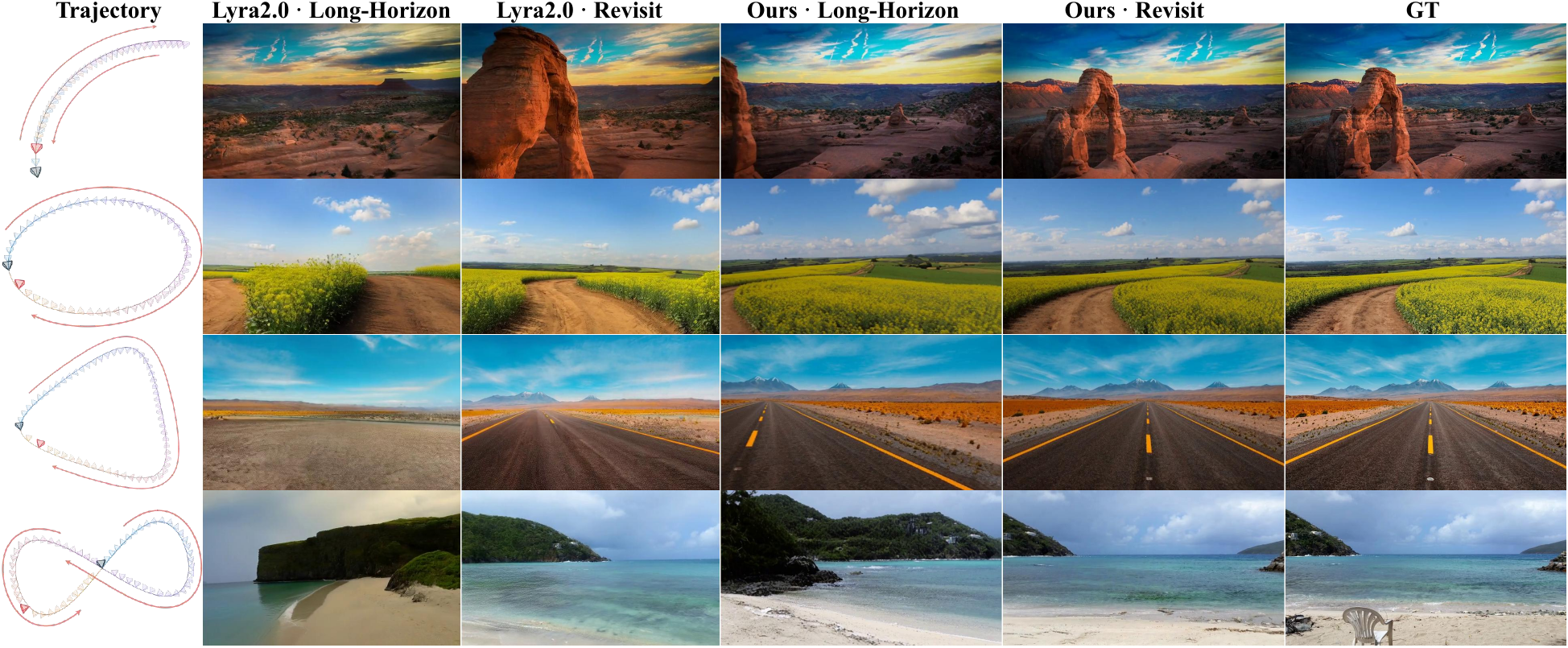}
    \caption{Qualitative comparison of long-horizon generation over 8 to 14 video chunks.
Each row shows the camera trajectory, frames selected to illustrate both extended generation quality and partial revisits to previously explored scenes, and the final revisit frames, alongside the ground truth (GT). The black and red markers indicate the starting viewpoint and the long-horizon observation viewpoint, respectively.
}
    \label{fig:qualitative_long}
\end{figure*}
% For each trajectory, we show frames generated near the end of the sequence and the final revisit frames, alongside the ground-truth reference (GT), to compare generation quality and scene consistency.

\noindent \textbf{Quantitative Comparison.}
PersistentMem achieves the second highest average score, with the best object control and content alignment, and competitive camera control and style consistency.
Its 3D consistency score remains below the strongest baselines, indicating room for improvement in general cross-view geometric consistency.
Notably, WorldScore 3D consistency evaluates geometry across generated frames, whereas our separate revisit evaluation specifically measures consistency when previously explored regions are revisited after extended generation.

For revisit consistency, Table~\ref{tab:revisit_short} reports the average performance over 2 to 6 video chunks.
PersistentMem achieves the best results across all three metrics, demonstrating its effectiveness in preserving scene geometry and appearance upon revisit.
Table~\ref{tab:revisit_long} further evaluates revisit consistency over extended generation lengths.
PersistentMem consistently achieves the lowest LPIPS across all generation lengths, demonstrating its ability to preserve scene geometry and appearance even after prolonged exploration.

\noindent \textbf{Qualitative Comparison.}
Fig.~\ref{fig:short_revisit} presents qualitative comparisons of scene revisits within six video chunks.
Compared with existing methods, PersistentMem better preserves scene geometry and appearance, producing revisit frames that more closely match the reference images.
For long-horizon qualitative comparisons, we select Lyra 2.0~\cite{shen2026lyra2} because it achieves competitive revisit consistency and strong overall generation quality on WorldScore.
Although OctWorld~\cite{lv2026octworld} achieves strong revisit scores in some settings, its lower WorldScore performance makes it more difficult to obtain stable long-horizon generation results.
Fig.~\ref{fig:qualitative_long} further compares generation results over 8 to 14 video chunks.
The selected frames demonstrate that PersistentMem maintains good visual quality at extended generation lengths while preserving spatial consistency when previously explored regions partially reenter the camera's field of view.
These results highlight the potential of PersistentMem to support long-horizon video generation while preserving previously established scene content.

Additional quantitative and qualitative results are provided in the supplementary material.

\subsection{Ablation Studies}
We conduct ablation studies to evaluate the effects of the memory representation, training strategy, and memory integration strategy.

We evaluate the effectiveness of our proposed memory mechanism by comparing different memory configurations, as reported in Table~\ref{tab:ablation_3d_memory}. Specifically, \textit{w/o Memory} denotes using only the last frame of the preceding chunk as the condition for generating the next chunk, without additional memory. \textit{Historical Frames} denote directly using selected frames from the preceding chunk as additional conditioning inputs, without 3D reconstruction or projection to the target views.

We further investigate the effectiveness of the proposed training strategy, with results reported in Table~\ref{tab:ablation_stage2}. \textit{Stage 1 Only} denotes the model after Stage 1 training. \textit{Stage 2} denotes the model obtained by resuming training from the Stage 1 checkpoint with the Stage 2 training strategy.

To evaluate the effect of memory representation on revisit consistency, we compare the proposed RGB-D keyframe memory with a Fused 3D Memory variant, as reported in Table~\ref{tab:ablation_unified_memory}. 
\textit{Fused 3D Memory} directly integrates the reconstructed 3D geometry from each newly generated chunk into a unified 3D representation. In contrast, \textit{Ours} preserves individual RGB-D keyframes and indexes their associated 3D samples using a shared sparse octree, without explicitly fusing geometry or appearance across views.

As shown in Tables~\ref{tab:ablation_3d_memory}--\ref{tab:ablation_unified_memory}, removing or replacing any of the proposed components leads to performance degradation, demonstrating the importance of each component in our framework.

\begin{table}[t]
    \centering
    \caption{Ablation study of different spatial memory representations for rollouts with 2–6 video chunks.}
    \label{tab:ablation_3d_memory}
    \setlength{\tabcolsep}{5pt}
    \small
    \vspace{-2mm}

    \begin{tabular}{l|ccc}
    \noalign{\hrule height 0.8pt}
    \textbf{Method} &
    \textbf{LPIPS $\downarrow$} &
    \textbf{SSIM $\uparrow$} &
    \textbf{PSNR $\uparrow$} \\
    \hline

    w/o Memory
    & 0.7498 & 0.3515 & 10.95 \\

    Historical Frames
    & 0.5424 & 0.4035 & 14.52 \\

    \hline
    \textbf{Full Model}
    & \textbf{0.3519} & \textbf{0.5169} & \textbf{18.33} \\

    \noalign{\hrule height 0.8pt}
    \end{tabular}
\end{table}

% \subsection{Effect of Stage 2 Training}

\begin{table}[t]
    \centering
    \caption{Ablation study of different training stages for rollouts with 2–6 video chunks.}
    \label{tab:ablation_stage2}
    \setlength{\tabcolsep}{5pt}
    \small
    \vspace{-2mm}

    \begin{tabular}{l|ccc}
    \noalign{\hrule height 0.8pt}
    \textbf{Method} &
    \textbf{LPIPS $\downarrow$} &
    \textbf{SSIM $\uparrow$} &
    \textbf{PSNR $\uparrow$} \\
    \hline

    Stage 1 Only
    & 0.3655 & 0.4747 & 17.56 \\

    Stage 2
    & 0.3797 & 0.4936 & 17.68 \\

    \hline
    \textbf{Full Model}
    & \textbf{0.3519} & \textbf{0.5169} & \textbf{18.33} \\

    \noalign{\hrule height 0.8pt}
    \end{tabular}
\end{table}

\begin{table}[t]
    \centering
    \caption{Ablation study comparing Fused 3D Memory with the proposed RGB-D keyframe memory for revisit consistency across rollouts with 8–14 video chunks.}
    \label{tab:ablation_unified_memory}
    \setlength{\tabcolsep}{5pt}
    \small
    \vspace{-2mm}

    \begin{tabular}{l|ccc}
    \noalign{\hrule height 0.8pt}
    \textbf{Method} &
    \textbf{LPIPS $\downarrow$} &
    \textbf{SSIM $\uparrow$} &
    \textbf{PSNR $\uparrow$} \\
    \hline

    Fused 3D Memory
    & 0.4364 & 0.4615 & 15.97 \\

    \hline
    \textbf{Ours}
    & \textbf{0.3848} & \textbf{0.4748} & \textbf{17.11} \\

    \noalign{\hrule height 0.8pt}
    \end{tabular}
\end{table}

\section{Conclusion}

In this paper, we presented PersistentMem, a continual 3D memory framework for long-horizon video world models.
Our key insight is to preserve individual RGB-D keyframes rather than fuse reconstructed geometry, allowing scene geometry and appearance to be retained for consistent reuse across viewpoints and revisits.
We organize these keyframes in a shared sparse octree and employ coverage-guided geometry selection to construct 3D representations for target views.
We further introduce a three-stage training strategy to support persistent memory conditioning.

Compared with existing methods, PersistentMem achieves more consistent revisits with competitive video quality. These results highlight the potential of persistent 3D memory for long-horizon world models.

\clearpage

\subsection*{LLM Usage Statement}
We used large language models to assist with language polishing, literature search and review, code debugging, and checking final results. We also used GPT-6-Astra as an agent for long-horizon task execution.

{
    \small
    \bibliographystyle{ieeenat_fullname}
    \bibliography{main}
}
\clearpage
\maketitlesupplementary
\appendix
\section{Additional Method Details}
\label{sec:supp_method}

We provide additional details of the memory representation and management procedures described in Secs.~3.2 and 3.3 of the main paper.
Specifically, we describe cross-chunk geometric alignment, alignment validation, incremental spatial indexing, and coverage-guided 3D construction.
These details clarify how historical RGB-D keyframes are reliably maintained and utilized for subsequent video generation.

\subsection{Memory Representation}
\label{sec:supp_memory_rep}

\noindent\textbf{Cross-Chunk Matching and Alignment.}
As illustrated in Fig.~2(a) of the main paper, we align newly generated frames with historical references to maintain geometric consistency across video chunks. Although camera trajectories are predefined, the generated frames may not strictly follow the prescribed motion. For example, when the prescribed camera trajectory specifies a one-meter translation, the generated frames may exhibit a smaller displacement, such as 0.8 meters, resulting in a mismatch between the prescribed camera poses and the actual visual content. Moreover, depth estimates from different chunks may exhibit inconsistent scales. Directly reconstructing geometry using the prescribed camera poses and estimated depths can therefore introduce spatial misalignment between historical and newly generated content.

Given a new video chunk, we first estimate the depth and geometric confidence of its candidate frames using MapAnything~\cite{keetha2026mapanything}. We initialize their camera poses using the relative camera transformations and the aligned pose of the preceding chunk, as described in Eq.~(6) of the main paper. We then establish feature correspondences between these candidate frames and historical references. 
Specifically, we extract SIFT features and establish bidirectional feature correspondences using a nearest-neighbor ratio test. For general camera motion, we select historical RGB-D keyframes with sufficient reliable matches and valid depth information. The initial keyframe is prioritized when reliable correspondences are available.

For a matched pixel $\mathbf{u}_{j,m}$ in the $j$-th historical RGB-D keyframe, we reconstruct its 3D position in the shared coordinate system:
\begin{equation}
    \mathbf{X}_m =
    \mathbf{R}_j
    \left(
    \bar{\mathbf{D}}_j(\mathbf{u}_{j,m})
    \mathbf{K}_j^{-1}
    \widetilde{\mathbf{u}}_{j,m}
    \right)
    + \mathbf{t}_j,
    \label{eq:supp_backprojection}
\end{equation}
where $\bar{\mathbf{D}}_j$ denotes the aligned depth of the historical RGB-D keyframe, $\mathbf{K}_j$ is the intrinsic matrix, and $(\mathbf{R}_j,\mathbf{t}_j)$ represents its aligned camera-to-world pose. The reconstructed 3D points are paired with their corresponding pixels in the current candidate frame, forming 3D--2D correspondences. 
% After removing duplicate matches, these correspondences are used to estimate the camera pose of the current candidate frame through EPnP-RANSAC, followed by Levenberg--Marquardt refinement.
After removing duplicate matches, these correspondences are used to estimate the camera pose of the current candidate frame through EPnP~\cite{lepetit2009epnp} with RANSAC~\cite{fischler1981random}, followed by Levenberg--Marquardt refinement.

\noindent\textbf{Geometric Validation.}
To ensure that only geometrically reliable RGB-D keyframes are retained in memory, we divide the matched correspondences into disjoint fitting and validation sets, denoted by $\mathcal{F}$ and $\mathcal{V}$, respectively. The fitting set is used for camera pose estimation, while the held-out validation set evaluates the estimated camera pose by measuring the reprojection errors of historical 3D points in the current candidate frame. Given the estimated camera-to-world pose $(\hat{\mathbf{R}}_t,\hat{\mathbf{t}}_t)$, the reprojection error of each validation correspondence is
\begin{equation}
    e_m =
    \left\|
    \pi\left(
    \mathbf{K}_t
    \hat{\mathbf{R}}_t^\top
    (\mathbf{X}_m-\hat{\mathbf{t}}_t)
    \right)
    -\mathbf{u}_{t,m}
    \right\|_2,
    \label{eq:supp_reprojection}
\end{equation}
where $\pi(\cdot)$ denotes perspective projection. We require sufficient fitting and validation correspondences, with validation points distributed across different image regions to ensure adequate spatial coverage. The estimated camera pose is accepted only when the reprojection errors satisfy the predefined validation thresholds.

After validating the camera pose, we separately align the predicted depth of the current candidate frame with the historical geometry while keeping the estimated camera pose fixed. Let $z_m$ denote the depth of a matched historical 3D point under the estimated camera pose, and $d_m$ denote the corresponding predicted depth of the candidate frame. We estimate a multiplicative depth-scale factor using the fitting correspondences:
\begin{equation}
    \gamma_t =
    \exp\left(
    \operatorname{median}_{m\in\mathcal{F}_d}
    \left(\log z_m-\log d_m\right)
    \right),
    \label{eq:supp_depth_scale}
\end{equation}
where $\mathcal{F}_d$ denotes the valid depth correspondences from the fitting set. The estimated scale is then evaluated on the held-out depth correspondences $\mathcal{V}_d$ using the normalized depth residual:
\begin{equation}
    r_m =
    \frac{|\gamma_t d_m-z_m|}
    {\max(\gamma_t d_m,z_m)},
    \label{eq:supp_depth_residual}
\end{equation}
The depth alignment is accepted only when the residuals on $\mathcal{V}_d$ satisfy the predefined validation thresholds. This separate validation reduces the risk of retaining depth estimates that are inconsistent with historical geometry.

Only candidate frames that pass both camera pose and depth-scale validation are retained as RGB-D keyframes, preventing geometrically inconsistent observations from being incorporated into memory.

\begin{figure}[t]
    \centering
    \includegraphics[width=\columnwidth]{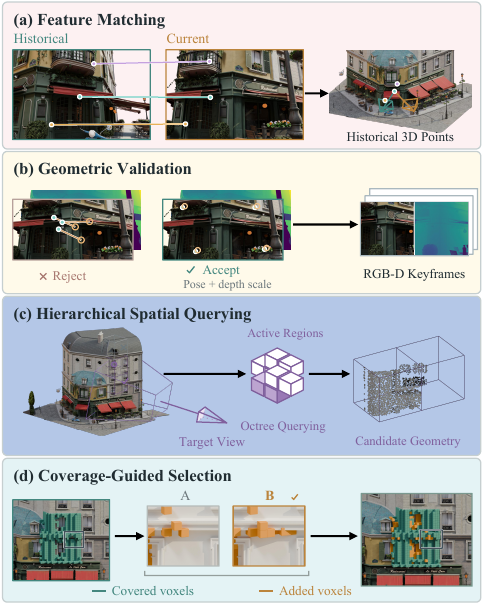}
    \caption{Additional illustration of PersistentMem.}
    \label{fig:supp_method}
    \vspace{-2mm}
\end{figure}

\subsection{Memory Management}
\label{sec:supp_memory_mgmt}

The goal of memory management is to efficiently construct 3D geometry with broad spatial coverage for subsequent video generation. To achieve this, we organize historical RGB-D keyframes using a shared sparse octree for efficient spatial indexing and querying, and progressively select complementary local geometry, which refers to geometry that covers spatial regions not yet represented by the currently selected geometry.

\noindent\textbf{Incremental Spatial Indexing.}
The shared sparse octree organizes historical RGB-D keyframes in a common spatial coordinate system without directly fusing their geometry. For each newly validated keyframe, its depth and aligned camera pose are used to backproject RGB-D samples into 3D space. These samples are assigned to octree nodes according to their spatial locations, while their associations with the original keyframes are preserved. Consequently, multiple keyframes observing the same spatial region can retain their individual geometry and appearance rather than being merged into a single representation. 
As new chunks are generated, newly validated RGB-D keyframes are incrementally indexed in the existing octree without rebuilding the entire spatial structure, while historical RGB-D keyframes remain available for subsequent spatial querying.

\noindent\textbf{Hierarchical Spatial Querying.}
Given the target camera trajectory, hierarchical spatial querying identifies the regions of historical memory relevant to the target views. By applying the frustum-based querying procedure described in Sec.~3.3 of the main paper, we obtain a collection of active spatial regions across the target trajectory. 
Only the geometry within these active spatial regions is considered for subsequent coverage-guided construction, avoiding unnecessary processing of historical geometry outside the target viewing frustums.
However, different historical keyframes may contain overlapping observations within the same active regions. Therefore, identifying active regions alone does not determine which geometry should be used for the target views.

\noindent\textbf{Coverage-Guided 3D Construction.}
To construct geometry from the active spatial regions, we define a candidate $\mathcal{P}_v$ as the collection of historical RGB-D samples associated with an active octree node $v$. Unlike frame-level retrieval, which selects entire historical keyframes, each candidate represents local geometry within a specific spatial region. A candidate may contain samples from multiple keyframes, while different candidates may contain overlapping geometric information.

The goal is to select complementary local geometry that provides additional spatial coverage for the target views. For example, two historical keyframes may observe the same building from different viewpoints, with one containing additional geometry of a side wall. Selecting entire keyframes may introduce redundant observations of the building facade, whereas selecting local geometry allows the side-wall region to contribute independently.

We define complementary local geometry as geometry that covers spatial regions not yet represented by the currently constructed geometry $\mathcal{G}$. To compare candidates from different octree levels, their occupied voxels are evaluated at a common spatial resolution. As described in Eq.~(10) of the main paper, the incremental coverage of each candidate measures the number of previously uncovered active voxels it contributes.

Based on this criterion, we iteratively select the candidate with the largest additional coverage and update the covered voxel set. Since the coverage gain is recomputed after each selection, candidates containing substantial overlap with previously selected geometry become less favorable, while those covering unexplored regions are prioritized. The process continues until no candidate provides additional active coverage, yielding the geometry $\mathcal{G}$ for the target views.

Overlapping voxels do not contribute additional coverage once they are covered by the selected geometry. However, this coverage calculation does not require removing or fusing the underlying RGB-D samples, which remain associated with their original keyframes.

Importantly, this selection constructs geometry for the current target chunk without permanently merging the stored RGB-D keyframes. The coverage criterion measures spatial occupancy rather than geometric accuracy, which is addressed by the preceding alignment and validation procedure.

\section{Additional Experimental Results}
\label{sec:supp_experiments}
\subsection{Revisit Consistency Across Historical Viewpoints}
\label{sec:supp_noninitial_revisit}

\noindent\textbf{Evaluation Protocol.}
We further evaluate revisit consistency by comparing frames generated when the camera visits the same prescribed viewpoint at different times during video generation.

To support this evaluation, we additionally design out-and-back camera trajectories, in which the camera follows an outbound path and subsequently retraces the same path in reverse. This design allows us to evaluate revisit consistency at multiple historical viewpoints along the trajectory, rather than relying on a single revisit. By providing multiple revisit pairs at different temporal intervals, these trajectories enable a more comprehensive assessment of spatial consistency during long-horizon generation.

For each generated video, we identify frame pairs corresponding to the same prescribed camera pose, excluding the initial input frame and the initial camera pose. We require a temporal separation of at least one video chunk between paired frames. Frame pairs are determined from the camera trajectories independently of image similarity, and both frames are taken from the generated video. To ensure fair comparisons, all methods are evaluated using the same image--trajectory cases and camera pose pairs, with frame indices mapped according to their respective video sampling configurations.

We evaluate revisit consistency using LPIPS. The scores are first averaged across valid frame pairs within each video and then equally across image--trajectory cases, preventing videos with more revisit pairs from receiving greater weight. The evaluation includes 77 cases, comprising 61 cases with 2--5 video chunks and 16 cases with 8 video chunks.

We further extend the evaluation in the main paper with additional experiments using out-and-back camera trajectories. 
We evaluate revisit consistency using LPIPS. The scores are first averaged across valid frame pairs within each video and then equally across image--trajectory cases, preventing videos with more revisit pairs from receiving greater weight. The evaluation covers video generation lengths of 2--5 and 8 chunks, with a total of 80 generated videos.

\begin{table}[t]
    \centering
    \caption{Revisit consistency across historical viewpoints using additional out-and-back camera trajectories.}
    \label{tab:historical_revisit}
    \setlength{\tabcolsep}{5pt}
    \small
    \vspace{-2mm}

    \begin{tabular}{l|ccc}
    \noalign{\hrule height 0.8pt}
    \textbf{Method} &
    \textbf{M2--M5 $\downarrow$} &
    \textbf{M8 $\downarrow$} &
    \textbf{Overall $\downarrow$} \\
    \hline

    Lyra 2.0~\cite{shen2026lyra2}
    & \underline{0.4366}
    & \underline{0.5504}
    & \underline{0.4603} \\

    SolarWM~\cite{huang2026solarwm}
    & 0.4507 & 0.5842 & 0.4784 \\

    OctWorld~\cite{lv2026octworld}
    & 0.4373 & 0.5814 & 0.4672 \\

    AlayaWorld~\cite{alayaworld}
    & 0.5397
    & 0.6249
    & 0.5574\\

    \hline
    \textbf{Ours}
    & \textbf{0.3692}
    & \textbf{0.5243}
    & \textbf{0.4014} \\

    \noalign{\hrule height 0.8pt}
    \end{tabular}
\end{table}

\noindent\textbf{Quantitative Results.}
Table~\ref{tab:historical_revisit} presents additional revisit consistency results obtained using the out-and-back camera trajectories designed for this evaluation. 
Here, M denotes the number of video chunks, with M2--M5 and M8 corresponding to generation lengths of 2--5 and 8 chunks, respectively.

PersistentMem achieves the lowest overall LPIPS of 0.4014, compared with 0.4603 for Lyra 2.0, representing a relative reduction of 12.8\%. Our method also achieves the lowest LPIPS for both M2--M5 and M8, indicating improved consistency between previously generated views and their subsequent revisits. 
These results further demonstrate the effectiveness of PersistentMem in maintaining spatial consistency during long-horizon video generation.

\subsection{Additional Qualitative Results}
\label{sec:supp_qualitative}

\noindent\textbf{Outdoor Scene Generation.}
We provide additional qualitative results of PersistentMem in outdoor environments. Additional generated results are presented in the following figures.

\clearpage

\begin{figure*}[!t]
    \centering
    \setlength{\abovecaptionskip}{3pt}
    \includegraphics[width=\textwidth]{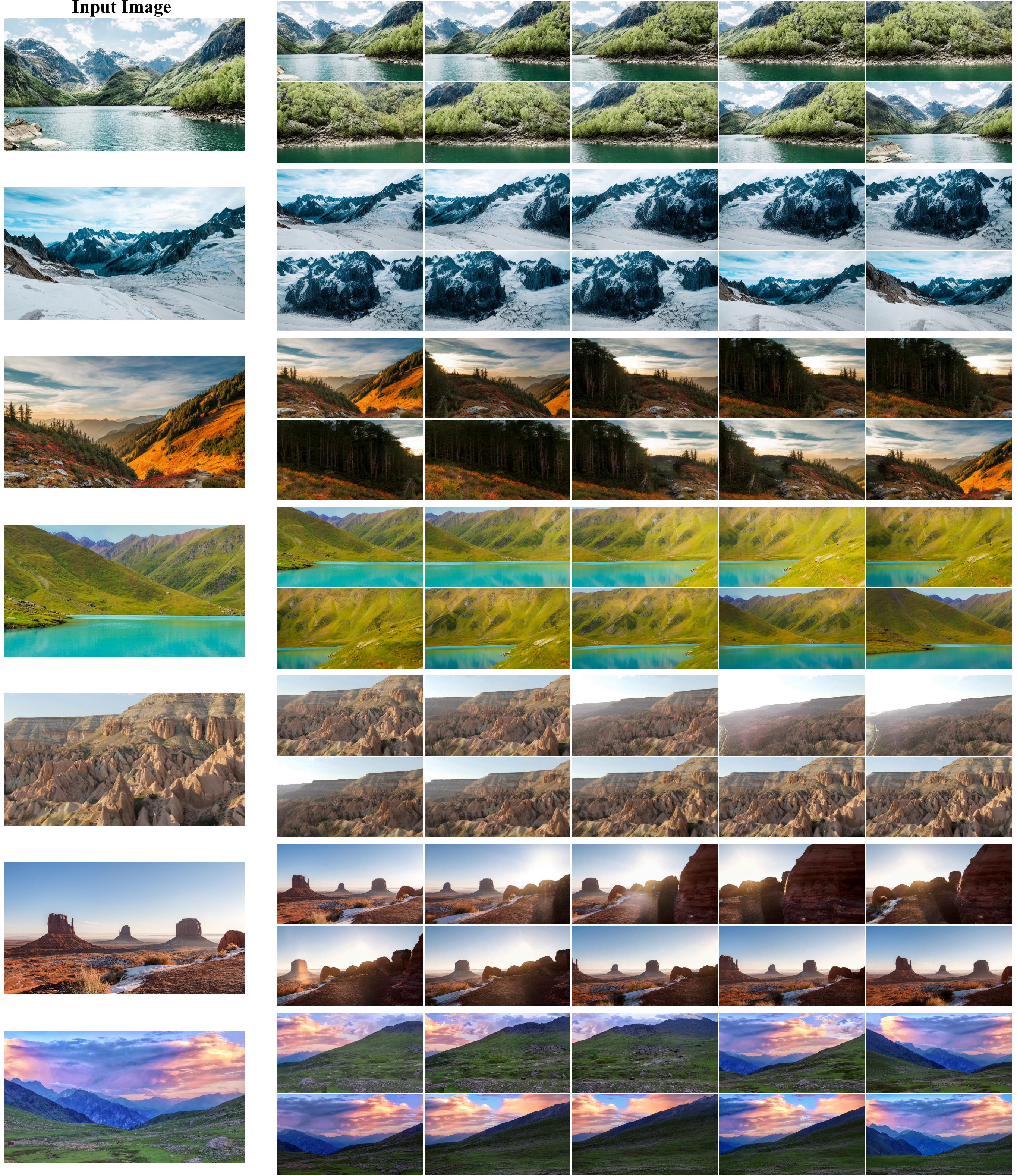}
    \caption{Outdoor generation results of PersistentMem. Representative frames are presented in temporal order to illustrate camera exploration across outdoor environments. Full videos are provided in the supplementary materials.
}
    \label{fig:supp_outdoor}
\end{figure*}

\begin{figure*}[!t]
    \centering
    \setlength{\abovecaptionskip}{3pt}
    \includegraphics[width=\textwidth]{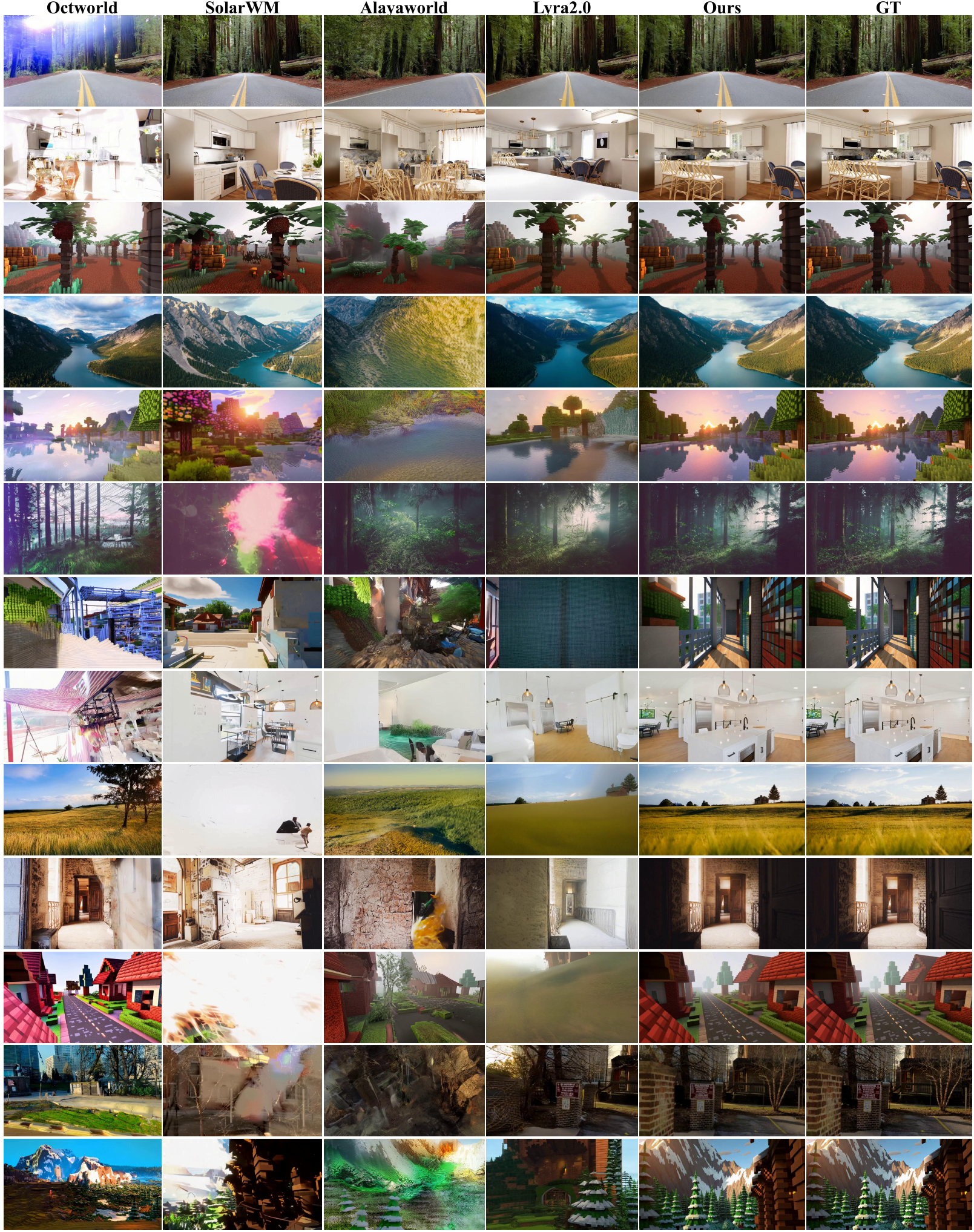}
    \caption{Additional qualitative comparisons of revisit consistency across different scenes and camera trajectories. GT is shown in the last column.
}
    \label{fig:supp_revisit}
\end{figure*}

\begin{figure*}[!t]
    \centering
    \setlength{\abovecaptionskip}{3pt}
    \includegraphics[width=\textwidth]{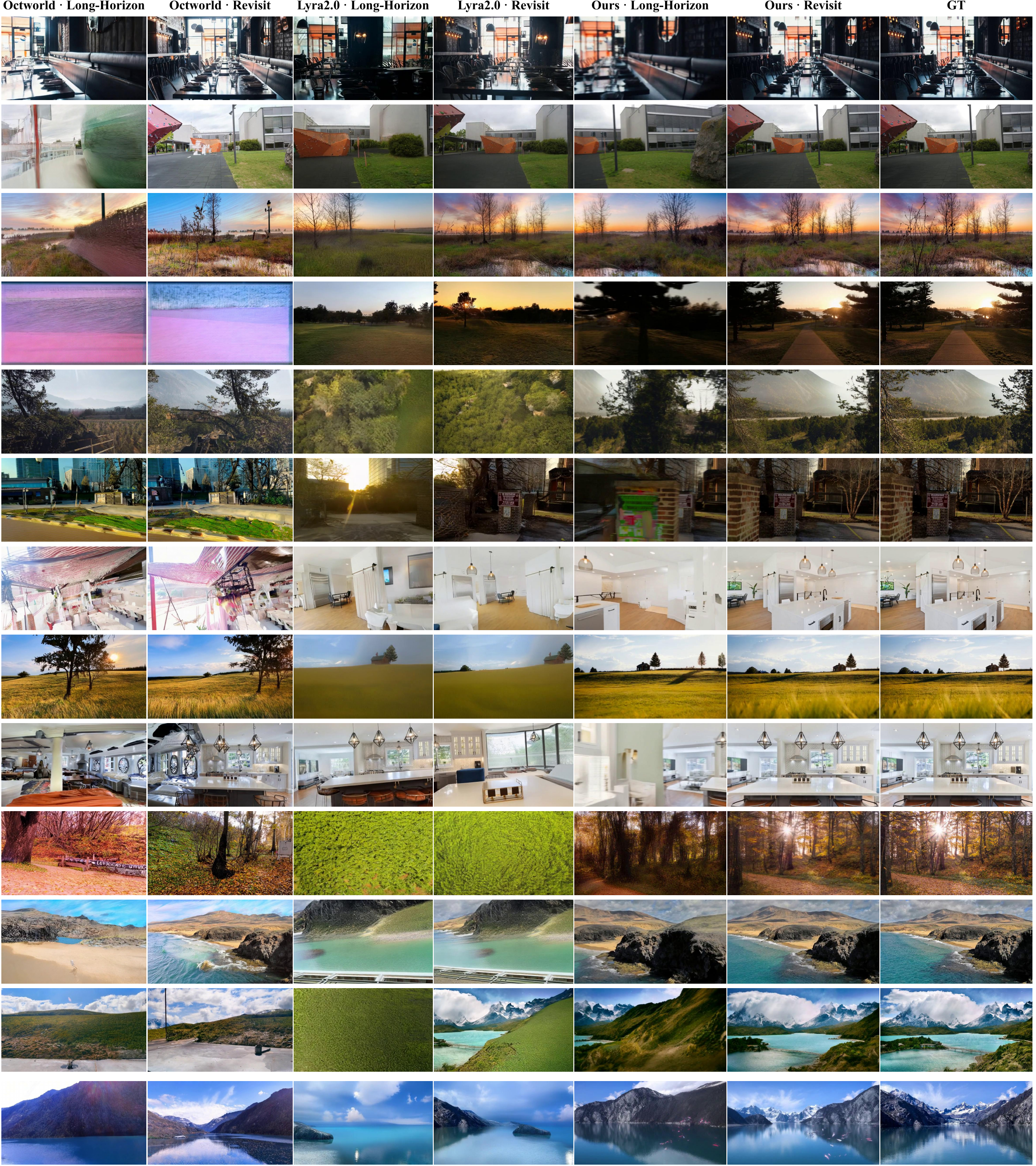}
    \caption{Additional qualitative comparisons of long-horizon generation and revisit consistency. Each row shows results from different methods for the same scene, with long-horizon and revisit frames taken at the same time point. Ground truth (GT) is shown in the last column.
}
    \label{fig:supp_long_horizon}
\end{figure*}

\end{document}